\pdfoutput=1
\documentclass{article}

\usepackage{microtype}
\usepackage{graphicx}
\usepackage{subcaption}
\usepackage{booktabs}
\usepackage{multirow}
\usepackage{xcolor}

\usepackage{hyperref}

\usepackage[preprint]{icml2027}

\usepackage{amsmath}
\usepackage{amssymb}
\usepackage{mathtools}
\usepackage{amsthm}
\usepackage[capitalize,noabbrev]{cleveref}

\theoremstyle{plain}

\theoremstyle{definition}

\theoremstyle{remark}

\newcommand{\liverua}{\textsc{LiveRUA}}
\icmltitlerunning{LiveRUA: Towards Real-Time, Physically Interactive Robot-Use Agents}

\begin{document}

\twocolumn[
  \icmltitle{LiveRUA: Towards Real-Time, Physically Interactive \\
    Robot-Use Agents}

  \icmlsetsymbol{equal}{*}
  \icmlsetsymbol{lead}{\textdagger}

  \begin{icmlauthorlist}
    \icmlauthor{Yixiang Zhu}{hkust,onerobotics,equal}
    \icmlauthor{Chenxi Xu}{hkust,equal}
    \icmlauthor{Jiangtao Xu}{onerobotics}
    \icmlauthor{Yusong Hu}{onerobotics,lead}
    \icmlauthor{Xinyu Chen}{hkust}
  \end{icmlauthorlist}

  \icmlaffiliation{hkust}{The Hong Kong University of Science and Technology (Guangzhou)}
  \icmlaffiliation{onerobotics}{OneRobotics}

  \icmlkeywords{Robot-Use Agents, Embodied AI, Streaming Vision-Language Models, Full-Duplex Interaction, Interruptible Execution, Physically Interactive Robotics}

  \vskip 0.04in
  \centerline{\footnotesize\textbf{Code \& Videos:} \href{https://github.com/boss-server-ops/LiveRUA}{\texttt{github.com/boss-server-ops/LiveRUA}} \quad\textbar\quad \textbf{Weights:} \href{https://huggingface.co/heart666888/LiveRUA-JoyAI-VL-8B-LoRA}{\texttt{LiveRUA-JoyAI-VL-8B-LoRA (HF)}}}
  \vskip 0.10in
]

\printAffiliationsAndNotice{\textsuperscript{*}Equal contribution. \textsuperscript{\textdagger}Project lead. }

\begin{abstract}
  Robot-use agents (RUAs) use vision-language models (VLMs) to write manipulation code, but run open-loop once motion starts, leaving robots blind to disturbances and deaf to speech.
Existing work leaves this gap open: faster planners stay open-loop, prior monitors emit bare stops or couple to VLAs, and reactive policies need end-to-end retraining instead of wrapping modular planners.
Making unmodified RUAs live is hard: VLMs up to 32B miss over half of stops, unified 7B--27B models hit a capacity--latency--precision trade-off while tested 7B--9B checkpoints fail at goal switching without replanning data, and decoupled monitors face ego-motion, rate shift, overfitting, and slow braking.
We present \liverua{}, an asynchronous three-loop framework pairing any frozen planner with a 0.99\% frozen-vision LoRA telemetry monitor and a 20--30\,Hz first-trigger soft-settle harness with variable-preserving unwind.
On 40 LIBERO-Live tasks across 3 seeds, \liverua{} holds 0.0\% false-positive rate (FPR) and scales zero-retraining from 9B to 27B to 54.2\% shift and 55.8\% 3D goal-switch success, $+17.5$\,pp over transcript-forwarding binary stopping.
Trained on simulation alone, it transfers zero-shot to 42 RoboDojo tasks at 0.70\% FPR and 90 trials across three 6-DoF real-robot tasks at 100\% interrupt success, 0.0\% false stops, and 156.8--229\,ms preemption triggers before $\sim$200\,ms soft-settle braking, while an offline 16\,kHz audio branch hits 98.11\% accuracy (77.7\% stop recall).

\end{abstract}

\section{Introduction}
\label{sec:intro}

\begin{figure*}[t]
  \centering
  \includegraphics[width=\textwidth]{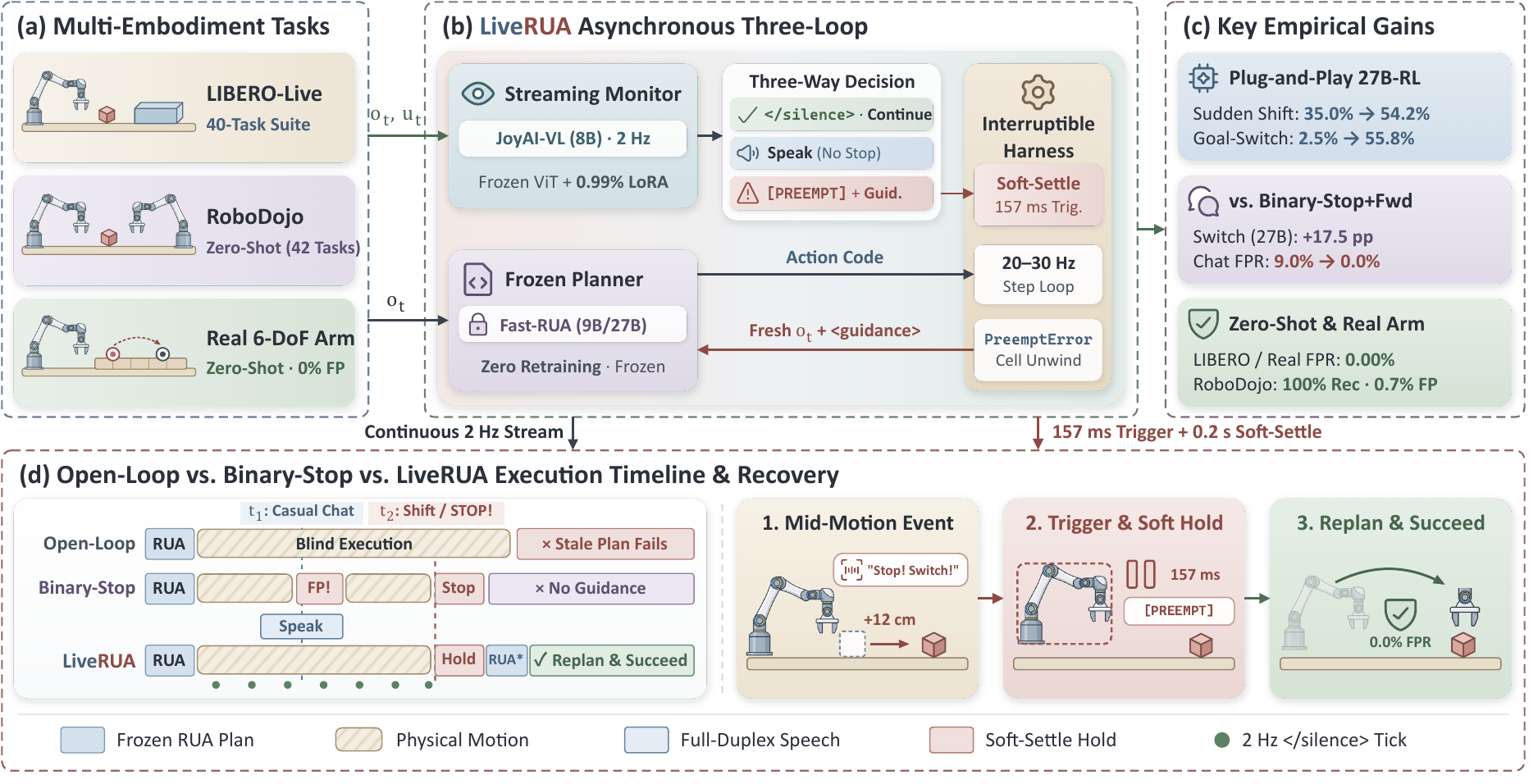}
  \vspace{-1.0mm}
  \caption{\textbf{Overview of \liverua{}.} (a)~Evaluation across LIBERO-Live, zero-shot RoboDojo, and a 6-DoF real arm. (b)~Asynchronous three-loop design pairing a frozen-ViT 0.99\% LoRA monitor with a frozen planner via a 20--30\,Hz harness. (c)~Key scaling and zero-shot gains. (d)~Timeline contrasting open-loop, binary-stop, and \liverua{} preemption.}
  \label{fig:overview}
\end{figure*}

Robot-use agents (RUAs) use vision-language models (VLMs) to write executable manipulation code~\citep{liang2023code,huang2023voxposer,huang2024rekep}.
In each round, a VLM inspects camera images, reasons over the scene, and emits motion commands through a tool harness, inheriting broad world knowledge that task-specific vision-language-action (VLA) policies~\citep{brohan2023rt2,kim2024openvla,black2024pi0} often lack.
In human-shared spaces, however, the physical world does not pause while a robot moves.
Consider an arm reaching across a counter to place a bowl on a plate: mid-reach, a person may slide the bowl 12\,cm aside or ask for the ketchup bottle instead, while a bystander casually remarks ``looks steady, keep going''.

Existing work leaves this mid-execution gap open for unmodified RUAs.
Faster planners such as PEAR~\citep{tang2026pear} and Fast-RUA~\citep{guo2026fastrua} cut single-turn planning below one second, but execution stays open-loop once motion starts, as illustrated in \cref{fig:overview}d.
Failure monitors~\citep{liu2023reflect,agia2024sentinel,duan2025aha,xu2025faildetect} run post-hoc or emit bare stops, VLA recovery monitors~\citep{li2026sentinelvla,yan2026vlafixbench} couple to VLAs without casual dialogue, and reactive VLAs~\citep{shi2024yay,shi2025hirobot,black2025rtc,tang2025vlash,shi2026streamingvla} need policy retraining instead of wrapping modular code planners.
Concurrent live-VLM runtimes~\citep{li2026robolive,yao2026streamrua} alter latent attention targets or rely on external 3D tracks rather than wrapping frozen RGB-only code planners.

Making unmodified RUAs live forces a core architectural choice: \textbf{should continuous perception, full-duplex dialogue, and long-horizon code planning be unified inside one omni-modal model, or decoupled across a frozen planner and a lightweight monitor?}
Intuition often favors prompting a larger VLM or jointly fine-tuning one model so perception and planning share context.
Under our tested budget (zero-retraining planner reuse without replanning labels), both options show sharp trade-offs: zero-shot VLMs up to 32B miss over half of stops at 46.8\% recall and 2.48\,s p90, while tested unified 7B--27B models face a capacity--latency--precision trade-off where 7B LoRA collapses code to 0.0\%, 7B full fine-tuning hits 0.9651 Macro-F1 at 39.1\% Python syntax, and 27B restores 100\% syntax at $2.4\times$ latency and higher false-positive rate (FPR).
Over 132 closed-loop runs, three unified 7B--9B checkpoints hold 0/1,109 false stops at 0.00\% FPR yet drop to 0.0\% goal-switch completion without post-preemption replanning data.

Decoupling preserves the frozen planner, but adapting a streaming VLM~\citep{chen2024videollmonline,xu2025qwen25omni,yao2026joyaivl} faces three concrete challenges.
First, active arm motion creates larger pixel changes than object shifts, and reach-only training suffers 21.4\% static FPR during carrying and pauses.
Second, changing polling rates shifts per-frame motion out of distribution, while unfreezing visual encoders overfits simulator rendering.
Third, full-sentence decoding delays stopping to $\sim$1\,s, whereas abrupt hard stops jerk held objects.

We address these challenges with \liverua{} in \cref{fig:overview}b through three coordinated components.
An asynchronous \emph{Three-Loop Formulation} separates constant-memory 2\,Hz monitoring from stateful code planning.
\emph{Execution-Grounded Adaptation} trains 0.99\% frozen-ViT LoRA on \texttt{JoyAI-VL-Interaction}~\citep{yao2026joyaivl} with telemetry, multi-phase negatives, and multi-rate polling.
Finally, a \emph{First-Trigger Soft-Settle Harness} at 20--30\,Hz starts 0.2\,s gripper-locked braking on the first preemption token and unwinds stale calls while preserving program variables.
Our contributions are threefold:
\begin{itemize}\setlength{\itemsep}{0.5pt}\setlength{\topsep}{2pt}\setlength{\leftmargin}{1.0em}
  \item \textbf{Empirical trade-offs of unified vs.\ decoupled live RUAs.} Across four zero-shot VLMs up to 32B, six unified 7B--27B models, and 132 closed-loop runs, we show why zero-shot VLMs fail, quantify unified models' capacity--latency--precision conflict and replanning gap, and demonstrate zero-ASR 16\,kHz audio monitoring at 98.11\% accuracy, 0.9512 F1, and 145.9\,ms, where ASR is automatic speech recognition.
  \item \textbf{Minimal three-loop decoupling and three design principles.} We combine our Three-Loop Formulation, Execution-Grounded Adaptation, and First-Trigger Soft-Settle Harness at 156.8\,ms trigger latency and 132\,ms time-to-first-token (TTFT), and distill three principles: ego-motion disentanglement, frequency--window coupling, and frozen-ViT out-of-distribution (OOD) stability.
  \item \textbf{40-task plug-and-play scaling and zero-shot transfer.} On 40 LIBERO-Live tasks, \liverua{} holds 0.0\% FPR over 7,911 steps, scales zero-retraining from 9B to 27B across 3 seeds to 54.2\% shift and 55.8\% 3D goal-switch success, $+17.5$\,pp over transcript-forwarding binary stopping, removes 4\,Hz false stops, and transfers zero-shot to 42 RoboDojo tasks at 0.70\% FPR and 90 trials across three 6-DoF real tasks at 100\% interrupt success, 0.0\% false stops, and 156.8--229\,ms preemption triggers.
\end{itemize}

\section{Related Work}
\label{sec:related_work}

\begin{table}[t]
  \centering
  \caption{\textbf{Positioning \liverua{} against prior paradigms.} Unlike open-loop RUAs, end-to-end VLAs, failure monitors, ungrounded streaming VLMs, and unified single models, \liverua{} delivers live perception, full-duplex chat, and guided preemption without retraining the planner.}
  \label{tab:related_comparison}
  \scriptsize
  \renewcommand{\arraystretch}{1.08}
  \setlength{\tabcolsep}{2.2pt}
  \begin{tabular*}{\columnwidth}{@{\extracolsep{\fill}}lcccc@{}}
    \toprule
    Paradigm & Live Vis. & Chat & Preempt & Plug-in \\
    \midrule
    Open-Loop RUAs & $\times$ & $\times$ & $\times$ & --- \\
    Reactive / Streaming VLAs & \checkmark & $\times$ & Partial & $\times$ \\
    Failure / VLA Monitors & Post / VLA & $\times$ & Stop / VLA & Partial \\
    Streaming / Omni VLMs & \checkmark & \checkmark & $\times$ & \checkmark \\
    Unified / Prompted VLMs & \checkmark & \checkmark & Low / 0\% sw. & $\times$ \\
    \textbf{\liverua{}} & \textbf{\checkmark} & \textbf{\checkmark} & \textbf{\checkmark} & \textbf{\checkmark} \\
    \bottomrule
  \end{tabular*}
\end{table}

\paragraph{Robot-Use Agents.}
Language- and VLM-driven robot agents generate executable programs, scene graphs, 3D value maps, or keypoint constraints over high-level primitives~\citep{ahn2022saycan,huang2022inner,liang2023code,singh2023progprompt,rana2023sayplan,huang2023voxposer,huang2024rekep}.
KnowNo~\citep{ren2023knowno} queries humans under ambiguity, RePLan~\citep{skreta2024replan} verifies subtasks between steps, and PEAR~\citep{tang2026pear} and Fast-RUA~\citep{guo2026fastrua} cut single-turn planning below one second, but execution stays open-loop once a primitive starts.
Concurrent live-RUA systems such as RoboLive~\citep{li2026robolive} extract targets from VLM latent attention, while StreamRUA~\citep{yao2026streamrua} validates buffered lines against external 3D tracks.
In contrast, \liverua{} wraps unmodified RGB-only code planners without altering model internals or external trackers, and directly compares decoupled against unified 7B--27B architectures.

\paragraph{Interactive and Streaming VLAs.}
End-to-end VLAs~\citep{brohan2023rt2,octo2024octo,kim2024openvla,black2024pi0,black2025pi05} and asynchronous or streaming stacks~\citep{kim2025openvlaoft,black2025rtc,shukor2025smolvla,tang2025vlash,shi2026streamingvla} map images directly to action chunks.
Hierarchical policies~\citep{bu2024robodual,han2024dpvla,nvidia2025groot,chen2025fastinslow} split reasoning from motor decoding, YAY Robot~\citep{shi2024yay} and Hi Robot~\citep{shi2025hirobot} take live corrections, and MIRA~\citep{lin2026mira} models full-duplex companion HRI.
However, these policies need embodiment-specific joint training and cannot wrap modular code-based RUAs zero-shot.

\paragraph{Failure Monitoring and Streaming VLMs.}
REFLECT~\citep{liu2023reflect} and AHA~\citep{duan2025aha} diagnose post-hoc, Sentinel~\citep{agia2024sentinel} and FAIL-Detect~\citep{xu2025faildetect} emit bare stops, and VLA monitors~\citep{li2026sentinelvla,yan2026vlafixbench} add active VLA recovery without casual dialogue or program-variable unwind for frozen code planners.
Streaming video and duplex speech-vision models~\citep{chen2024videollmonline,zhang2024flashvstream,wang2024mmduet,qian2025dispider,chen2025livecc,defossez2024moshi,fu2025vita15,bai2025qwen25vl,xu2025qwen25omni,yao2026joyaivl} and frozen-LLM adapters like Freeze-Omni~\citep{wang2025freezeomni} enable low-latency dialogue, but lack grounding in robot telemetry, gripper state, and physical braking.
\cref{tab:related_comparison} summarizes how \liverua{} bridges these areas via a frozen-vision telemetry monitor and soft-settle unwind.

\section{Method: Decoupling vs.\ Unification and \liverua{}}
\label{sec:method}

\begin{figure*}[t]
  \centering
  \includegraphics[width=\textwidth]{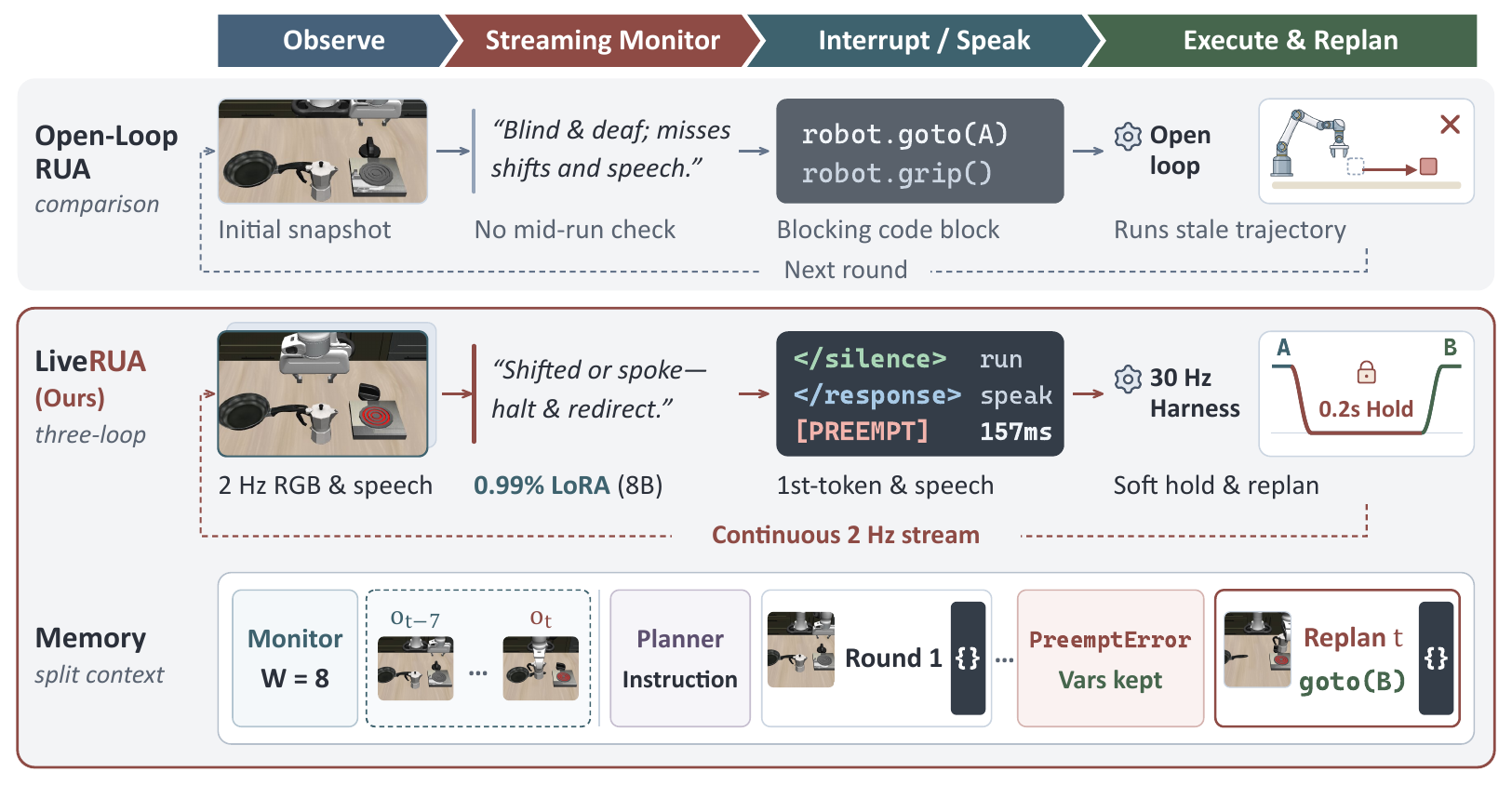}
  \vspace{-1.0mm}
  \caption{\textbf{Method overview of \liverua{}.} Unlike open-loop execution at top, \liverua{} runs an 8-frame frozen-ViT LoRA monitor asynchronously alongside the frozen planner. On the first preemption token, the harness runs a 0.2\,s gripper-locked soft-settle hold, captures a fresh frame, and unwinds stale calls while keeping program variables intact.}
  \label{fig:method_roadmap}
\end{figure*}

We formalize the architectural trade-off between unifying and decoupling live physical interaction in \cref{fig:method_roadmap}.
Assuming only that an open-loop RUA exposes interruptible low-level primitives and readable execution state, \cref{sec:method_dual} states the three structural tensions motivating three-loop decoupling, \cref{sec:method_sys1} derives our execution-grounded monitor adaptation and three design principles, and \cref{sec:method_harness} specifies the first-trigger soft-settle harness, latency budget, and serving footprint.

\subsection{Why Decouple? Structural Tensions and Three-Loop Formulation}
\label{sec:method_dual}

A standard open-loop RUA operates in discrete rounds: given an initial RGB camera frame $o_{t_0}$ and multi-turn program memory $\mathcal{M}$, a planner $\pi_{\text{slow}}$ synthesizes a program $P \sim \pi_{\text{slow}}(o_{t_0}, \mathcal{M})$ and executes the motion blindly for several seconds.
Unifying continuous perception, dialogue, and code planning inside one model is appealing, but faces three testable structural tensions.
First, \textbf{context scaling conflict}: keeping program variables valid requires preserving the planner's multi-turn memory $\mathcal{M}$. Injecting camera frames at polling rate $f_s$ expands its key-value (KV) cache linearly with elapsed time $t$ to $\mathcal{O}(f_s t)$ visual frames, slowing attention quadratically, whereas truncating history erases active variables.
Second, \textbf{output-distribution conflict}: planners trained to emit multi-line Python code on every turn clash with a live monitor that must stay silent on $>90\%$ of frames, answer casual remarks without pausing, and fire a preemption token only on real disturbances.
Third, \textbf{capacity--latency coupling}: preserving 24K Python coding syntax demands larger models such as 27B backbones, which slows high-frequency monitoring and prevents one worker from polling frames while generating multi-second code blocks. Optional decode-time cancellation is noted in Appendix~\ref{sec:app_details}.

\paragraph{Unified Single-Model Counterparts.}
To test all three tensions directly, we train two unified families jointly on 38,544 zero-truncation 24K trajectories comprising 25,696 RUA code rollouts and 12,848 monitor clips.
Specifically, we construct \emph{action-first} \texttt{Unified-RUA-9B/27B} from \texttt{Fast-RUA} and \emph{omni-first} \texttt{Omni-RUA-7B} from \texttt{Qwen2.5-Omni-7B}, alongside a Stage-2 16\,kHz audio split for zero-ASR monitoring, and evaluate them against zero-shot VLMs up to 32B in \cref{sec:exp_omni}.

\liverua{} resolves these tensions with three concurrent loops on separated timescales, shown in \cref{fig:overview}b and \cref{alg:liverua}:
a 20--30\,Hz control harness $\mathcal{H}$, a bounded-window 2\,Hz streaming monitor $\pi_{\text{fast}}$, and the frozen planner $\pi_{\text{slow}}$ invoked strictly on demand.
At each monitor tick $t$, $\pi_{\text{fast}}$ reads a rolling window of the latest $W{=}8$ RGB frames $o_{t-W+1:t}$, kinematic telemetry $s_t$, and any live human utterance $u_t$, bounding its KV cache to a constant $\mathcal{O}(W)$ frames independent of episode duration $t$ and emitting a three-way monitor decision $m_t$:
\begin{equation}
  \begin{aligned}
    m_t &= \pi_{\text{fast}}\!\bigl(o_{t-W+1:t},\, s_t,\, u_t\bigr) \\
        &\in \{\textsc{Silent},\, \textsc{Speak},\, \textsc{Preempt}\}.
  \end{aligned}
  \label{eq:tristate}
\end{equation}
Under \cref{eq:tristate}, \textsc{Silent} leaves motion untouched, \textsc{Speak} replies while the arm keeps moving, and \textsc{Preempt} instructs $\mathcal{H}$ to brake immediately and hand refreshed visual and semantic context back to $\pi_{\text{slow}}$.

\subsection{Execution-Grounded Adaptation and Three Design Principles}
\label{sec:method_sys1}

We instantiate $\pi_{\text{fast}}$ on the 8B streaming VLM \texttt{JoyAI-VL-Interaction}~\citep{yao2026joyaivl}, pretrained for live video dialogue with native silence, response, and delegation tokens.
It is not an off-the-shelf plug-in: zero-shot \texttt{JoyAI-VL-Interaction} misses 100\% of visual shifts on LIBERO-Live in \cref{sec:exp_libero} and 96.8\% of stops on our 186-clip benchmark in \cref{sec:exp_omni} due to lacking execution-phase grounding.

\paragraph{Structured Telemetry and Output Grammar.}
At each tick $t$, we pair the $384{\times}384$ RGB frame with a one-line execution-state record $s_t = (\texttt{op},\, \texttt{progress},\, \texttt{step},\, \texttt{tcp},\, \texttt{holding})$ reporting the active primitive, completion fraction, step count, end-effector pose, and binary grasp flag, plus any live \texttt{[HUMAN]} utterance $u_t$ provided as text in simulation, ASR transcript on hardware, or raw 16\,kHz audio in \cref{sec:exp_omni}.
Disabling hidden chain-of-thought prefixes keeps silent checks at 85--100\,ms.
The monitor emits \texttt{</silence>} for \textsc{Silent} and \texttt{</response> <reply>} for \textsc{Speak}. For \textsc{Preempt}, it emits \texttt{</response> <ack> </delegation> [PREEMPT:reason] <guidance>}, where \texttt{<guidance>} instructs $\pi_{\text{slow}}$ in one sentence.
In our counter example, normal reach emits \texttt{</silence>}, ``looks steady'' triggers \texttt{</response> <reply>} without pausing, and a 12\,cm bowl shift or ketchup redirect triggers \texttt{[PREEMPT]} to brake and replan.

\paragraph{Frozen-Vision LoRA and Balanced Curriculum.}
We freeze the vision tower and projector and train only language-backbone LoRA weights of rank $r{=}32$ and $\alpha{=}64$, 87.3M of 8.85B parameters or 0.99\%, via token-level negative log-likelihood.
Reach-only training caused 21.4\% static FPR across 6/28 runs, all after inter-primitive pauses or during carrying with \texttt{holding=True}.
Our curriculum pairs 6 preempt-free negative slots over full pick--lift--carry--place cycles and chatter with 8 positive slots covering $+12$\,cm shifts, drift, goal switches, and verbal stops across 1,883 clips from 32 LIBERO training tasks (first 8 per suite), taking $\sim$25\,min on one GPU with the final 2 tasks per suite held out.

\paragraph{Three General Principles for Streaming Robot Monitors.}
Our controlled ablations in \cref{sec:exp_ablations} and unification study in \cref{sec:exp_omni} distill three cross-architecture design principles.
First, \emph{Ego-Motion Disentanglement}: active arm motion produces larger frame diffs than object shifts, leaving pixel-diff F1 at only 0.104 in Appendix~\ref{sec:app_details}. Conditioning on execution telemetry $s_t$ helps distinguish self-motion from external disturbances and lifts 5-seed unseen shift recall by $+37.5$\,pp from 50.0\% to 87.5\%.
Second, \emph{Frequency--Window Coupling Law}: a fixed $W$-frame window spans $W / f_s$ seconds. Raising polling rate $f_s$ shrinks this span and reduces per-frame motion inversely with $f_s$, driving normal trajectories out-of-distribution at 4--5\,Hz. Multi-rate 1/2/4\,Hz training with elapsed-time tags eliminates 4\,Hz false stops at 0/396, or 0.00\%.
Third, \emph{Frozen-ViT Cross-Embodiment Stability}: unfreezing visual encoders overfits to simulator rendering. Keeping the vision tower and projector frozen cuts zero-shot RoboDojo static FPR by $5.4\times$, from 3.95\% to 0.73\%, and single-model Omni-RUA FPR by $4\times$, from 0.36\% to 0.09\%.

\subsection{First-Trigger Soft-Settle Harness and Serving Footprint}
\label{sec:method_harness}

Waiting for a full spoken reply and guidance sentence delays stopping to $\sim$1\,s, whereas cutting motor commands abruptly jerks the arm and drops held objects.
\liverua{} resolves this tradeoff with a non-blocking 20--30\,Hz harness $\mathcal{H}$ outside $\pi_{\text{slow}}$, detailed in \cref{alg:liverua}: $\pi_{\text{fast}}$ streams tokens over Server-Sent Events (SSE), and $\mathcal{H}$ passes the latest replanning guidance $g_{\text{prev}}$, initially empty, back to $\pi_{\text{slow}}$.

\begin{algorithm}[t]
  \caption{\liverua{} Asynchronous Preemption \& Unwind}
  \label{alg:liverua}
  \scriptsize
  \begin{algorithmic}[1]
    \REQUIRE Frozen planner $\pi_{\text{slow}}$, monitor $\pi_{\text{fast}}$, harness $\mathcal{H}$, memory $\mathcal{M}$, guidance $g_{\text{prev}}{\leftarrow}\varnothing$
    \WHILE{task not complete}
      \STATE $P \leftarrow \pi_{\text{slow}}(o_t, \mathcal{M}, g_{\text{prev}})$; dispatch $P$ asynchronously on $\mathcal{H}$
      \WHILE{$P$ is executing}
        \STATE Stream $\pi_{\text{fast}}(o_{t-W+1:t}, s_t, u_t)$ at $f_s{=}2$\,Hz via SSE
        \IF{first \textsc{Preempt} trigger token arrives}
          \STATE $\mathcal{H}.\text{DiscardWaypoints}()$; $\mathcal{H}.\text{LockGripper}()$ \COMMENT{Hold width}
          \STATE $\mathcal{H}.\text{VelocityDampedHold}(5\text{ steps} \approx 0.2\,\text{s})$ \COMMENT{Parallel decode}
          \STATE Await \texttt{<ack>}, \texttt{<guidance>} $\to g_{\text{prev}}$; capture post-settle $o_t$
          \STATE Raise \texttt{PreemptError}$(g_{\text{prev}})$; unwind $P$ preserving $\mathcal{M}$; \textbf{break}
        \ELSIF{token signals \textsc{Speak}}
          \STATE Emit \texttt{<reply>} concurrently while $\mathcal{H}$ continues $P$
        \ENDIF
      \ENDWHILE
    \ENDWHILE
  \end{algorithmic}
\end{algorithm}

\paragraph{First-Trigger Braking, Latency Budget, and Unwind.}
As soon as the first preemption trigger token arrives over SSE, $\mathcal{H}$ discards queued waypoints, locks the current gripper width, and runs a 5-step velocity-damped pose hold lasting $\approx 0.2$\,s, overlapping deceleration with asynchronous decoding of \texttt{<ack>} and \texttt{<guidance>}.
Total disturbance-to-rest latency decomposes transparently as:
\begin{equation}
  T_{\text{stop}} = T_{\text{poll}} + T_{\text{trigger}} + T_{\text{settle}}.
  \label{eq:latency}
\end{equation}
Here $T_{\text{poll}} \in [0, 1/f_s]$ is the polling or ASR wait, up to 500\,ms at 2\,Hz for unsynchronized visual events. The trigger term $T_{\text{trigger}}$ is model latency to the first preemption token, measured at 156.8\,ms with 132\,ms TTFT on hardware and $\sim$6.5$\times$ faster than full-sentence decoding. Finally, $T_{\text{settle}} \approx 200$\,ms is soft-settle deceleration.
Once settled, $\mathcal{H}$ captures a fresh frame $o_t$ and raises \texttt{PreemptError}$(g_{\text{prev}})$, unwinding stale lines in $P$ while keeping active variables $\mathcal{M}$ intact so $\pi_{\text{slow}}$ replans cleanly from $(o_t, \mathcal{M}, g_{\text{prev}})$.
Appendix~\cref{tab:footprint} summarizes serving footprint and latency across decoupled and single-model deployments.

\section{Experiments}
\label{sec:experiments}

\begin{table*}[!t]
  \centering
  \caption{\textbf{Decoupled vs.\ unified monitoring on the 186-clip (1,220-turn) benchmark.} ZS denotes zero-shot and P/R denotes precision/recall. Action retention checks 64 held-out 24K runs for \texttt{<tool\_call>} tags and valid Python AST.}
  \label{tab:omni_study}
  \scriptsize
  \renewcommand{\arraystretch}{1.01}
  \setlength{\tabcolsep}{0pt}
  \begin{tabular*}{\textwidth}{@{\extracolsep{\fill}}llccccccc}
    \toprule
    Model / Variant & Monitor Modality & Mon.\ Acc. & Macro-F1 & Speak F1 & Stop P / R & FPR (False/N) & Lat.\ p50 & \texttt{<tool\_call>} / AST \\
    \midrule
    \multicolumn{9}{l}{\emph{Zero-Shot VLMs and Direct Planner Prompting (No Monitor SFT)}} \\
    \texttt{JoyAI-VL-Interaction} (8B, ZS) & RGB + Text & 90.98\% & 0.5156 & 0.5161 & 100.0 / 3.2 & \textbf{0.00\%} (0/1,126) & 90.2\,ms & --- \\
    \texttt{Qwen2.5-Omni-7B} (ZS) & RGB + Text & 89.75\% & 0.5456 & 0.4848 & 55.0 / 11.7 & 0.80\% (9/1,126) & 134.7\,ms & --- \\
    \texttt{Fast-RUA-27B-RL} (ZS Planner) & RGB + Text & 94.18\% & 0.7607 & 0.7297 & 97.5 / 41.5 & 0.09\% (1/1,126) & 336.5\,ms & Native XML \\
    \texttt{Qwen3-VL-32B-Instruct} (4$\times$, ZS) & RGB + Text & 94.92\% & 0.8403 & 0.9538 & 81.5 / 46.8 & 0.89\% (10/1,126) & 246.7\,ms$^*$ & --- \\
    \midrule
    \multicolumn{9}{l}{\emph{Jointly Fine-Tuned Unified Single Models and Raw Audio Input}} \\
    \texttt{Unified-RUA-9B} (Full, Ep 2) & RGB + Text & 96.56\% & 0.8978 & \textbf{1.0000} & 100.0 / 55.3 & \textbf{0.00\%} (0/1,126) & 170.5\,ms & \textbf{100.0\%} / 98.4\% \\
    \texttt{Unified-RUA-27B} (LoRA $r{=}64$) & RGB + Text & 96.31\% & 0.9044 & \textbf{1.0000} & 82.7 / 66.0 & 1.16\% (13/1,126) & 332.4\,ms & \textbf{100.0\% / 100.0\%} \\
    \texttt{Omni-RUA-7B} (LoRA $r{=}64$) & RGB + Text & 97.46\% & 0.9197 & 0.9552 & 92.0 / 73.4 & 0.53\% (6/1,126) & 238.1\,ms & 0.0\% / 0.0\% \\
    \texttt{Omni-RUA-7B} (Full, Frz.\ ViT Ep 2) & RGB + Text & \textbf{98.61\%} & \textbf{0.9651} & \textbf{1.0000} & 97.5 / 84.0 & 0.18\% (2/1,126) & 137.4\,ms & 96.9\% / 39.1\% \\
    \texttt{Omni-RUA-7B} (Full, Unfrz.\ ViT) & RGB + Text & 98.52\% & 0.9586 & 0.9846 & 95.2 / \textbf{85.1} & 0.36\% (4/1,126) & 145.0\,ms & 98.4\% / 59.4\% \\
    \textbf{\texttt{Omni-RUA-7B-Audio-S2}} & \textbf{RGB + Raw 16\,kHz} & 98.11\% & 0.9512 & \textbf{1.0000} & 97.3 / 77.7 & 0.18\% (2/1,126) & 145.9\,ms & 95.8\%$^\dagger$ / 39.6\%$^\dagger$ \\
    \midrule
    \multicolumn{9}{l}{\emph{Decoupled Monitor (Ours, 0.99\% Frozen-ViT LoRA, Paired with Frozen Planner)}} \\
    \textbf{\liverua{} (JoyAI-8B LoRA)} & \textbf{RGB + Text} & 97.70\% & 0.9382 & \textbf{1.0000} & 98.5 / 71.3 & 0.09\% (1/1,126) & \textbf{87.8\,ms} & \textbf{Frozen Planner} \\
    \bottomrule
  \end{tabular*}
  \vspace{-1.5mm}
  \begin{flushleft}
    \tiny $^*$\texttt{Qwen3-VL-32B-Instruct} has heavy tail latency (p90 $= 2{,}480.6$\,ms). $^\dagger$Measured on 48/64 completed action runs. Text-mode monitoring matched unseen-speaker raw audio (98.11\% Acc, 0.9512 F1) with zero external ASR. Ep 1 Frozen-ViT \texttt{Omni-RUA-7B} reached 0.09\% FPR (1/1,126), $4\times$ below Unfrozen-ViT (0.36\%).
  \end{flushleft}
  \vspace{0.5mm}
\end{table*}

Our experiments test decoupling against unification across four stages.
\cref{sec:exp_omni} evaluates zero-shot VLMs, unified 7B--27B models, raw 16\,kHz audio, and our decoupled monitor.
\cref{sec:exp_libero} tests decoupled \liverua{} on 40 LIBERO-Live tasks and 9B$\to$27B scaling, \cref{sec:exp_ablations} ablates our three principles, and \cref{sec:exp_robodojo,sec:exp_real} measure zero-shot transfer to RoboDojo and 6-DoF hardware.

\subsection{Evaluating Unification: Zero-Shot VLMs, Single-Model Scaling, and Native Audio}
\label{sec:exp_omni}

Can prompting a larger VLM or jointly fine-tuning one model solve live physical interaction?
We evaluated four zero-shot VLMs up to 32B, our six unified 7B--27B models from \cref{sec:method_dual}, and our decoupled monitor on the 186-clip benchmark and Stage-2 16\,kHz audio split of 6,418 train and 76 unseen-speaker \texttt{.wav} clips.
\cref{tab:omni_study}, \cref{fig:results_overview}b, and 132 closed-loop runs on 1$\times$RTX~5090 in Appendix~\cref{tab:app_omni_cl} showed four findings.

\emph{Zero-shot VLMs failed regardless of scale, while 0.99\% LoRA unlocked fast monitoring.}
Zero-shot 8B \texttt{JoyAI} caught 3.2\% of stops, \texttt{Fast-RUA-27B-RL} hit 41.5\% at 336.5\,ms, and \texttt{Qwen3-VL-32B} missed 50/94 stops at 46.8\% recall, 246.7\,ms p50, and 2,480.6\,ms p90.
Adding 0.99\% frozen-ViT LoRA lifted stop recall $+68.1$\,pp to 71.3\% (98.5\% prec., 0.9382 F1, 1.0000 Speak F1) at \textbf{87.8\,ms p50} and \textbf{0.09\% FPR} (1/1,126), $1.6\times$--$3.8\times$ faster than unified models.

\emph{Single-model scaling hit a capacity--latency--precision conflict.}
With rank-64 LoRA, \texttt{Omni-RUA-7B} reached 0.9197 F1 but collapsed to \textbf{0.0\%} \texttt{<tool\_call>}.
Full fine-tuning at Epoch 2 achieved \textbf{98.61\%} accuracy and \textbf{0.9651} F1 at 137.4\,ms while stalling at 39.1\% Python AST, whereas freezing the ViT at Epoch 1 cut FPR $4\times$ from 0.36\% to 0.09\%.
Scaling to \texttt{Unified-RUA-27B} restored \textbf{100.0\%} AST, JSON, and API validity across all 64 runs, but paid a \textbf{$2.4\times$ latency tax} at 332.4\,ms and 1.16\% FPR.

\emph{Without replanning data, decoupling preserved recovery while raw audio unified offline monitoring.}
Over 132 runs on 8 tasks (4 seen, 4 unseen), three unified 7B--9B checkpoints held \textbf{0/1,109 FPR} in 135--198\,ms with 91.7\% aggregate switch recall (\texttt{Omni-RUA-7B} Ep~1: 87.5\% shift, 100\% switch), yet stalled at \textbf{37.5\% static and 0.0\% switch completion} without replanning data, whereas decoupled \liverua{} on 8 unseen tasks (\cref{sec:exp_libero,sec:exp_ablations}) hit 60.0\% static / 35.0\% shift on 9B and 87.5\% / 66.7\% on 27B.
Offline, \texttt{Omni-RUA-7B-Audio-S2} hit \textbf{98.11\% acc., 0.9512 F1, 77.7\% stop recall, and 0.18\% FPR at 145.9\,ms p50} on 16\,kHz audio without ASR (hardware runs use ASR).

\subsection{Decoupled \liverua{}: 40-Task LIBERO-Live and Plug-and-Play Scaling}
\label{sec:exp_libero}

\begin{figure*}[!t]
  \centering
  \includegraphics[width=\textwidth]{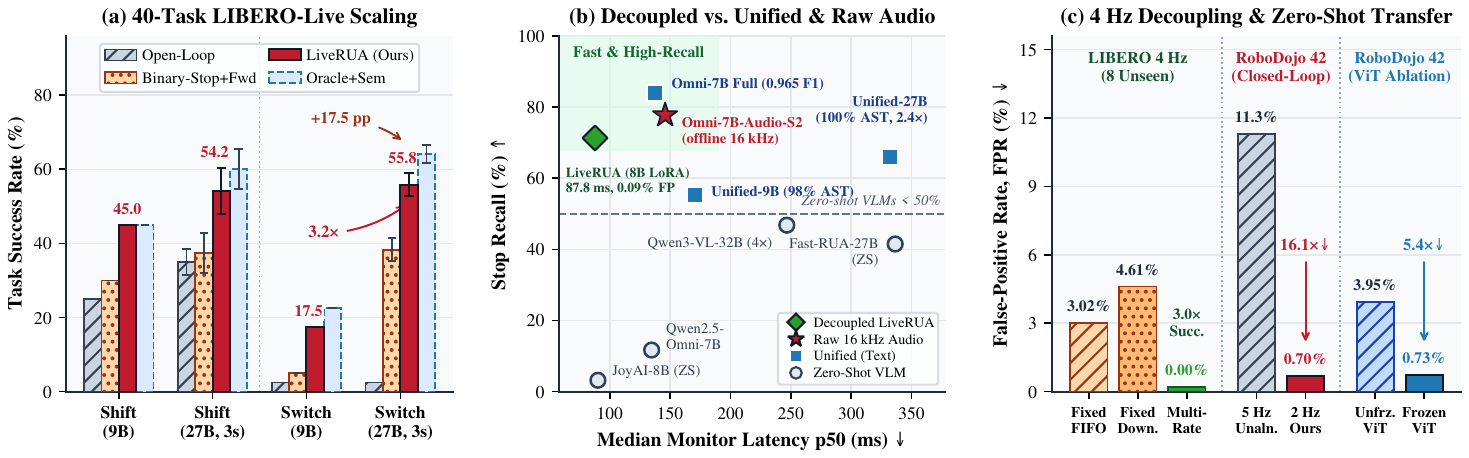}
  \vspace{-1.0mm}
  \caption{\textbf{Overview of scaling, latency--recall trade-offs, and false-stop reduction.} (a)~Zero-retraining 9B$\to$27B scaling on 40 LIBERO-Live tasks (27B over 3 seeds, $N{=}120$), bounded by Oracle+Sem. (b)~Monitor latency vs.\ stop recall on 186 clips, comparing zero-shot VLMs, unified models, raw 16\,kHz audio, and decoupled \liverua{}. (c)~False-positive rate reduction from multi-rate training, 2\,Hz alignment, and frozen ViT.}
  \label{fig:results_overview}
\end{figure*}

\begin{table*}[!t]
  \centering
  \caption{\textbf{40-task LIBERO-Live results on \texttt{Fast-RUA-9B-SFT} and zero-retraining \texttt{Fast-RUA-27B-RL} at 2\,Hz.} All rates are percentages except Reply (0--1) and Latency (ms). GT denotes ground-truth triggers.}
  \label{tab:libero_main}
  \scriptsize
  \renewcommand{\arraystretch}{1.00}
  \setlength{\tabcolsep}{0pt}
  \begin{tabular*}{\textwidth}{@{\extracolsep{\fill}}lrrrrrrrrrrr}
    \toprule
    & Static & \multicolumn{2}{c}{Target Shift} & \multicolumn{2}{c}{Verbal Stop} & \multicolumn{2}{c}{Casual Chat} & \multicolumn{2}{c}{Goal Switch (3D)} & \multicolumn{2}{c}{Summary} \\
    \cmidrule(lr){2-2}\cmidrule(lr){3-4}\cmidrule(lr){5-6}\cmidrule(lr){7-8}\cmidrule(lr){9-10}\cmidrule(lr){11-12}
    Method & Succ. & Succ. & Rec. & Rec. & FPR & Reply & FPR & Succ. & Rec. & FPR (False/Steps) & Lat., ms \\
    \midrule
    \multicolumn{12}{l}{\emph{\texttt{Fast-RUA-9B-SFT} (1 seed, $N{=}40$ per scenario, all-interactive FPR)}} \\
    Open-Loop (9B) & \textbf{80.0} & 25.0 & 0.0 & 0.0 & 0.0 & 0.00 & 0.0 & 2.5$^*$ & 0.0 & 0.0\% (0/0) & 0.0 \\
    Zero-Shot JoyAI (9B) & 75.0 & 22.5 & 0.0 & 0.0 & 0.0 & 1.00 & 0.0 & 0.0 & 15.0 & 0.0\% (0/1,931) & 90.9 \\
    Decoupled VCD (9B) & 72.5 & 27.5 & 0.0 & 97.5 & 0.0 & 0.98 & 0.0 & 15.0 & 97.5 & 0.0\% (0/1,961) & 0.8 \\
    Binary-Stop+Fwd (9B) & --- & 30.0 & 87.5 & 87.5 & 0.0 & 0.00 & 8.9 & 5.0 & 100.0 & 2.0\% (39/1,983) & 113.7 \\
    \textbf{\liverua{} (9B, Ours)} & 77.5 & \textbf{45.0} & \textbf{87.5} & \textbf{100.0} & \textbf{0.0} & \textbf{1.00} & \textbf{0.0} & \textbf{17.5} & \textbf{97.5} & \textbf{0.0\% (0/1,967)} & 118.6 \\
    Oracle+Sem (9B, Upper) & --- & 45.0 & 100.0 & 100.0 & 0.0 & 1.00 & 0.0 & 22.5 & 100.0 & 0.0\% (GT) & 0.0 \\
    \midrule
    \multicolumn{12}{l}{\emph{\texttt{Fast-RUA-27B-RL} (3 seeds, $N{=}120$ on Static/Shift/Switch, 1 seed on Stop/Chat, zero monitor retraining)}} \\
    Open-Loop (27B) & 87.5{\tiny$\pm$0.0} & 35.0{\tiny$\pm$3.5} & 0.0 & 0.0 & 0.0 & 0.00 & 0.0 & 2.5{\tiny$\pm$0.0}$^*$ & 0.0 & 0.0\% (0/0) & 0.0 \\
    Binary-Stop+Fwd (27B) & 87.5{\tiny$\pm$2.0} & 37.5{\tiny$\pm$5.4} & 90.0 & 85.0 & 0.0 & 0.00 & 9.0$^\dagger$ & 38.3{\tiny$\pm$3.1} & 100.0 & 0.0\%$^\ddagger$ (0/4,117) & --- \\
    \textbf{\liverua{} (27B, Ours)} & \textbf{88.3{\tiny$\pm$2.4}} & \textbf{54.2{\tiny$\pm$6.2}} & \textbf{90.0} & \textbf{100.0} & \textbf{0.0} & \textbf{1.00} & \textbf{0.0} & \textbf{55.8{\tiny$\pm$3.1}} & \textbf{100.0} & \textbf{0.0\%$^\ddagger$ (0/4,177)} & 113.5 \\
    Oracle+Sem (27B, Upper) & 87.5{\tiny$\pm$0.0} & 60.0{\tiny$\pm$5.4} & 100.0 & 100.0 & 0.0 & 1.00 & 0.0 & 64.2{\tiny$\pm$2.4} & 100.0 & 0.0\% (GT) & 0.0 \\
    \bottomrule
  \end{tabular*}
  \vspace{-1.0mm}
  \begin{flushleft}
    \tiny $^*$On one task, switched and original target zones overlap. $^\dagger$1-seed Chat incurs 40/445 (9.0\%) false stops. $^\ddagger$Matched 3-seed FPR across the 360 Static, Shift, and Switch runs only, excluding 1-seed Chat. Including 1-seed Stop and Chat gives 0/5,056 on 27B and 0/7,911 across all 680 combined 9B+27B runs.
  \end{flushleft}
\end{table*}

\paragraph{Setup, Objective 3D Grading, and Fair Baselines.}
Built on LIBERO~\citep{liu2023libero}, LIBERO-Live spanned 40 tasks: \textbf{32 training} (first 8/suite) and \textbf{8 unseen} (final 2/suite).
Instantiating our counter example, it injected step-35 \emph{static}, $+12$\,cm \emph{target shift}, \emph{verbal stop}, bystander \emph{casual chat}, and \emph{goal switch} events, plus slow-drift runs for 240 total 9B runs, extending beyond moving-only LIBERO-Dynamic~\citep{ren2026liberodynamic}.
Rather than an LLM judge, \emph{goal switch} checked final MuJoCo 3D coordinates within 14\,cm horizontally and $-4$ to $+16$\,cm vertically.
All methods wrapped the same frozen planner in \cref{tab:libero_main}, \texttt{Fast-RUA-9B-SFT}~\citep{guo2026fastrua} or \texttt{Fast-RUA-27B-RL}.
\textbf{Open-Loop} ran the planner alone, and \textbf{Zero-Shot JoyAI} ran unmodified \texttt{JoyAI-VL-Interaction}~\citep{yao2026joyaivl}.
\textbf{Decoupled VCD} (Visual Change Detection) paired ASR with a calibrated frame-diff detector in Appendix~\ref{sec:app_details}.
\textbf{Binary-Stop} emitted bare stops from our LoRA monitor, while \textbf{Binary-Stop+Fwd} also forwarded raw transcripts.
Finally, \textbf{\liverua{}} ran our full framework, while \textbf{Stop-Only} and \textbf{Oracle+Sem} used ground-truth triggers at 0\% FPR for bare stops versus semantic prompts.

\paragraph{Structured Guidance on 9B.}
In \cref{tab:libero_main} top, Open-Loop 9B dropped from 80.0\% static to 25.0\% on shifts and ignored speech, while Zero-Shot JoyAI and Decoupled VCD missed every shift at 0.0\% recall with pixel-diff F1 at 0.104.
Over 240 9B runs covering 0/2,855 clean calls at 113.5\,ms, \liverua{} kept 77.5\% static with 0/425 false stops, matched Oracle+Sem at 45.0\% on shifts, and handled 100\% of stops and chat at 0.0\% FPR.
Bare Binary-Stop on 9B scored 0.0\% on goal switching with 7.3\% chat FPR (35/479 chat steps), and Binary-Stop+Fwd hit 5.0\% with 8.9\% chat FPR, whereas \liverua{} reached 17.5\% overall and 37.5\% unseen, $3.5\times$ above 9B Stop-Only Oracle at 5.0\%.

\begin{table*}[!t]
  \centering
  \caption{\textbf{Controlled ablations on 8 unseen LIBERO-Live tasks (\texttt{Fast-RUA-9B-SFT}) and 42-task RoboDojo replay.} Top: 5-seed core ablations ($N{=}40$ per cell) vs.\ our full 2\,Hz monitor. Bottom: 1-seed RoboDojo and 4\,Hz ablations.}
  \label{tab:ablations}
  \scriptsize
  \renewcommand{\arraystretch}{0.96}
  \setlength{\tabcolsep}{0pt}
  \begin{tabular*}{\textwidth}{@{\extracolsep{\fill}}llccccl}
    \toprule
    Dimension & Variant & Static Succ.\ / FPR & Shift Succ. & Shift Rec. & Shift FPR & Secondary / OOD Outcome \\
    \midrule
    \multicolumn{7}{l}{\emph{5-Seed Core Ablations on 8 Unseen LIBERO-Live Tasks ($N{=}40$ per cell, 2\,Hz, GS: Goal Switch)}} \\
    Window & $W=1$ & 55.0\% / 0.63\% & 20.0\% & 67.5\% & 0.74\% & 19/1,513 false stops \\
    & $W=4$ & 52.5\% / 0.00\% & 30.0\% & 90.0\% & 0.00\% & 0/1,548 false stops, 106.2\,ms p50 \\
    & \textbf{$W=8$ Soft-Settle (Ours)} & \textbf{60.0\% / 0.00\%} & \textbf{35.0\%} & \textbf{87.5\%} & \textbf{0.00\%} & \textbf{0/2,101 false stops, 85.7\% / 78.1\% stable, 37.5\% GS} \\
    Telemetry & w/o \texttt{[EXEC\_STATE]} & 52.5\% / 0.00\% & 22.5\% & \textbf{50.0\%} & 0.00\% & \textbf{Shift recall drops $-37.5$\,pp} \\
    Braking & Hard-Stop (0-step) & --- & 35.0\% & 90.0\% & 0.00\% & \textbf{0.0\% stable}, 42.5\% GS (n.s., $p{=}0.727$) \\
    \midrule
    \multicolumn{7}{l}{\emph{1-Seed RoboDojo ($N{=}42$) and 4\,Hz Polling ($N{=}8$ Unseen LIBERO) Ablations}} \\
    Vision Tower & \textbf{Frozen ViT (Ours)} & \textbf{62.5\% / 0.00\%} & \textbf{37.5\%} & \textbf{87.5\%} & \textbf{0.00\%} & RoboDojo 42 FPR \textbf{0.73\%} (3/409) \\
    & Unfrozen ViT & 50.0\% / 0.00\% & 25.0\% & 87.5\% & 0.00\% & RoboDojo 42 FPR \textbf{3.95\%} ($5.4\times$ higher) \\
    Polling (@4\,Hz) & Fixed 2\,Hz (FIFO / Down.) & 50.0\% / 3.29--5.45\% & 12.5\% & 25.0--62.5\% & 2.79--3.88\% & Total 4\,Hz FPR 3.02--4.61\% \\
    & \textbf{Multi-Rate (1/2/4\,Hz)} & \textbf{62.5\% / 0.00\%} & \textbf{37.5\%} & \textbf{75.0\%} & \textbf{0.00\%} & Total 4\,Hz FPR \textbf{0.00\%} (0/396), \textbf{$3.0\times$ shift succ.} \\
    \bottomrule
  \end{tabular*}
  \vspace{0.5mm}
\end{table*}
\begin{figure*}[!t]
  \centering
  \includegraphics[width=0.75\textwidth]{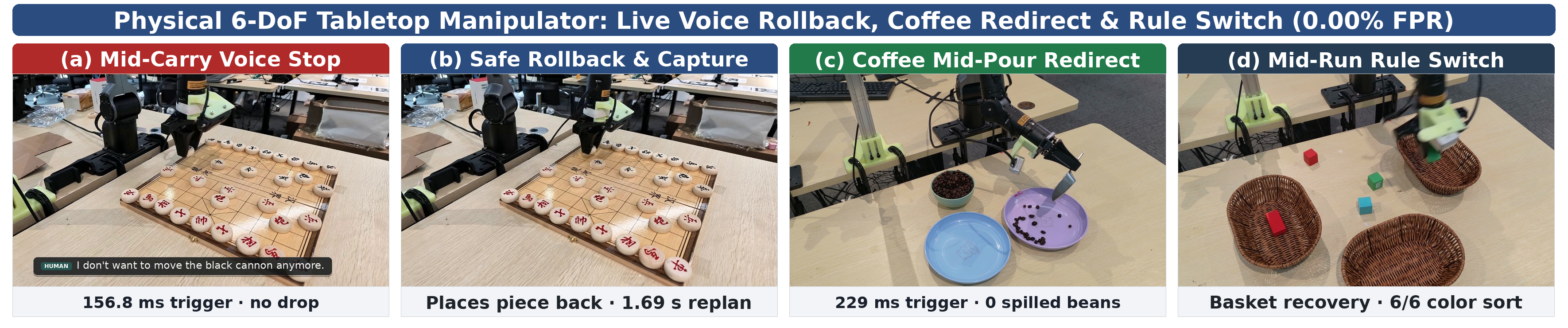}
  \vspace{-1.0mm}
  \caption{\textbf{Zero-shot 6-DoF real-robot rollouts (0.00\% per-tick FPR, 90-trial stats in \cref{tab:real_robot_90}).} (a--b)~Mid-carry voice stop triggers 0.2\,s soft-settle in 156.8\,ms without dropping and rolls back in 1.69\,s. (c)~Coffee scoop triggers soft-settle in 229\,ms mid-pour with zero spills. (d)~Rule switch completes 6/6 grasps.}
  \label{fig:real_robot}
\end{figure*}

\paragraph{Plug-and-Play 9B$\to$27B Scaling.}
On 27B, we ran high-variance closed-loop replanning across 3 seeds and deterministic speech triggers across all 40 tasks over 879 monitor steps.
Attaching the same frozen monitor to FP8 \texttt{Fast-RUA-27B-RL} in \cref{tab:libero_main} and \cref{fig:results_overview}a lifted shift success to $54.2{\pm}6.2\%$, gaining $+19.2$\,pp over Open-Loop and $+16.7$\,pp over Binary-Stop+Fwd.
It scaled 3D goal switching $3.2\times$ over 9B to $55.8{\pm}3.1\%$, ahead of Open-Loop by $+53.3$\,pp and Binary-Stop+Fwd by $+17.5$\,pp, with 0.0\% FPR across 0/4,177 3-seed and 0/7,911 combined steps.
\liverua{} stayed strictly bounded by Oracle+Sem on both dynamic scenarios, below 60.0\% on shifts and 64.2\% on switches, while matching it on static tasks at 88.3\% vs.\ 87.5\%.
All four 40-task dynamic gains over Open-Loop and Binary-Stop+Fwd pass paired McNemar tests at $p < 10^{-3}$ (exact paired and split tests in Appendix~\cref{tab:app_mcnemar}).
Auxiliary 1-seed 27B baselines matched this ranking: VCD scored 32.5\% on shift and switch, bare Binary-Stop hit 2.5\% on switch with 7.7\% chat FPR, and Stop-Only Oracle hit 25.0\%.
By split (Appendix~\cref{tab:app_seen_unseen_27b,tab:app_mcnemar}), 27B shift gains came mainly from 32 seen tasks (55/96 vs.\ 35/96 Binary-Stop+Fwd), whereas 8 unseen shifts were planner-bounded (10/24 vs.\ 10/24, Oracle+Sem 11/24 at 91.7\% recall).
Goal-switch gains held on both splits (51/96 vs.\ 34/96 seen, 16/24 vs.\ 12/24 unseen at 0/828 FPR, matching Oracle 16/24 though wide at $N{=}24$), and excluding the target-overlap task kept 39-task gains at 54.7\% vs.\ 0.0\% Open-Loop and 37.6\% Binary-Stop+Fwd.

\subsection{Validating the Three Design Principles}
\label{sec:exp_ablations}

To isolate what made decoupled monitoring reliable, \cref{tab:ablations} and \cref{fig:results_overview}c ablated each component alongside curriculum design, where multi-phase negatives cured 21.4\% static FPR and disabling thinking cut silent latency from 132 to 85--100\,ms.%

Across 5 seeds, shrinking $W{=}8$ to $W{=}1$ cut shift recall 20.0\,pp and shift success 15.0\,pp with 19/1,513 false stops, while dropping \texttt{[EXEC\_STATE]} cut shift recall 37.5\,pp from 87.5\% to 50.0\% and shift success to 22.5\%, showing strong reliance on execution telemetry.
Against 0-step hard stops, 5-step soft-settle matched shift success at 35.0\% with no significant difference on goal switching at 37.5\% vs.\ 42.5\% ($p{=}0.727$), while lifting post-brake stability from 0.0\% to 85.7\% on shifts and 78.1\% on goal switches within 2.6\,mm drift.
In 1-seed OOD and rate ablations, unfreezing ViT raised RoboDojo FPR $5.4\times$ from 0.73\% to 3.95\%, while multi-rate 1/2/4\,Hz training eliminated 4\,Hz false stops at 0/396 and tripled shift success to 37.5\%.

\subsection{Zero-Shot Transfer to Dual-Arm RoboDojo}
\label{sec:exp_robodojo}

Zero-shot transfer on dual-arm Isaac Sim~5.1 RoboDojo~\citep{chen2026robodojo} (\cref{fig:results_overview}c, Appendix~\cref{tab:robodojo_42}, \cref{fig:robodojo}) held 0.70\% FPR (24/3,427 ticks across 168 2\,Hz runs, $16.1\times$ below 11.3\% at 5\,Hz), lifted static success 9.5\%$\to$11.9\%, and hit 100\% stop recall and chat at 161.4\,ms.
Across 378 offline streams, \liverua{} hit 100\% recall with 0.00 unprompted/ep at 76.1\,ms vs.\ 38--40\% misses for Naive/ZS JoyAI.

\subsection{Zero-Shot Sim-to-Real Deployment}
\label{sec:exp_real}

Finally, we deployed the 23.6\,GB BF16 monitor and 31.1\,GB FP8 \texttt{Fast-RUA-27B-RL} on dual RTX~5090s onto a 6-DoF arm at 30\,Hz with zero real frames in \cref{fig:real_robot}, \cref{tab:real_robot_90}, and Appendix~\cref{tab:real_robot}.
\begin{table}[!b]
  \centering
  \vspace{1.0mm}
  \caption{\textbf{Zero-shot 6-DoF real-robot evaluation (30 trials/task, zero real frames).} \liverua{} achieves 100\% interrupt reliability, 100\% soft-settle safety, and 0/90 false stops.}
  \label{tab:real_robot_90}
  \scriptsize
  \renewcommand{\arraystretch}{1.00}
  \setlength{\tabcolsep}{1.2pt}
  \begin{tabular*}{\columnwidth}{@{\extracolsep{\fill}}lccc@{}}
    \toprule
    Zero-Shot Task (Live Event) & Int.\ Succ. & Soft-Settle & Trial FP \\
    \midrule
    Chess (voice stop + rollback) & \textbf{30/30} & \textbf{30/30} (no drop) & \textbf{0/30} \\
    Coffee (mid-pour redirect) & \textbf{30/30} & \textbf{30/30} (no spill) & \textbf{0/30} \\
    Blocks (shape$\to$color switch) & \textbf{30/30} & --- & \textbf{0/30} \\
    \midrule
    \textbf{Overall (90 Trials)} & \textbf{90/90 (100\%)} & \textbf{60/60 (100\%)} & \textbf{0/90 (0\%)} \\
    \bottomrule
  \end{tabular*}
  \vspace{-1.0mm}
  \begin{flushleft}
    \tiny Dash (---): empty-arm switch. Trial FP counts per-trial false stops. Instrumented runs verify 0.00\% per-tick FPR (0/211, 0/34) and 156.8--229\,ms trigger latency before 0.2\,s soft-settle (\cref{fig:real_robot}a,c, \cref{sec:exp_real}, Appendix~\cref{tab:real_robot}).
  \end{flushleft}
\end{table}
Across 90 zero-shot runs in \cref{tab:real_robot_90}, \liverua{} hit 90/90 interrupt success, 60/60 zero-drop/zero-spill safety, and 0/90 false stops.
Six instrumented SSE trials over 211 ticks held 0.00\% per-tick FPR, replying mid-carry in 286--288\,ms and redirecting in 1.15--1.16\,s.
In \cref{fig:real_robot}a--d, chess voice stop hit 132\,ms TTFT and triggered 0.2\,s soft-settle in 156.8\,ms (0/43 FPR, $\sim$6.5$\times$ faster than full decoding) before 1.69\,s rollback, coffee redirect triggered in 229\,ms with zero spills (0/34 FPR), and rule switch completed 6/6 grasps.

\section{Limitations}
\label{sec:limitations}

Four boundaries remain.
First, \emph{slow drift} at 0.045--0.08\,m/s stays at 12.5\% and 0.0\% recall, and $2\times$ oversampling hurts RoboDojo FPR in Appendix~\ref{sec:app_details}.
Second, \emph{unified replanning}: 7B--9B models hold 0.00\% FPR and 98.11\% offline audio accuracy yet 0.0\% switch success without replanning data.
Third, \emph{evaluation scope}: RoboDojo base success is 9.5--11.9\%, 90-trial 6-DoF counts measure preemption and braking rather than full replanning completion, and randomized disturbance timing without step-progress telemetry remains to isolate pure kinematics.
Fourth, \emph{serving}: recovery is planner-bounded, 27B uses two GPUs (Appendix~\cref{tab:footprint}), and fast triggers plus 0.2\,s braking need joint limits.

\section{Conclusion}
\label{sec:conclusion}

We studied unifying versus decoupling perception, dialogue, and code planning for live RUAs.
Under tested budgets without replanning data, unified 7B--27B models face capacity--latency trade-offs and tested 7B--9B checkpoints fail at goal switching, whereas \liverua{} wraps frozen planners at 0.0\% FPR, 9B$\to$27B scaling, and zero-shot transfer.
Replanning data for 16\,kHz audio models and optical flow for slow drift remain promising next steps.

% Ethics and broader impact statements.
\clearpage
\section*{AI Use Statement}
We used AI coding and writing assistants to help author evaluation scripts, figure generation code, and draft prose. All simulation rollouts, real-robot experiments, statistical checks, and scientific claims were independently executed and verified by the authors.

\section*{Impact Statement}
This paper presents a framework for continuous visual monitoring, full-duplex human-robot interaction, and safe mid-motion preemption in code-based robot-use agents. Enabling sub-200\,ms first-token preemption triggering with velocity-damped soft-settle stopping and natural spoken confirmation can improve physical safety and usability in human-shared manipulation workspaces. As with any autonomous manipulation system, real-world deployment requires hardware joint limits, collision envelopes, and human-in-the-loop oversight.

\bibliography{references}
\bibliographystyle{icml2027}

\newpage
\appendix
\onecolumn
\section{Implementation, Extended Ablations, and Hardware Details}
\label{sec:app_details}

\subsection{Streaming Monitor Prompt, Output Grammar, and Baseline Definitions}
The execution-aware streaming monitor receives the timestamped RGB frame, the structured \texttt{[EXEC\_STATE]} line (active primitive, completion fraction, step count, end-effector pose, and binary grasp flag), and any live \texttt{[HUMAN]} utterance.
It emits one of three native outputs:
\texttt{</silence>},
\texttt{</response> <reply>}, or
\texttt{</response> <ack> </delegation> [PREEMPT:reason] <guidance>}.
During both training and vLLM serving, chain-of-thought prefixes are disabled by setting \texttt{enable\_thinking=false} in the chat template.

\paragraph{Baseline Routing, Objective 3D Grading, and Optional Decode Proxy.}
\textbf{Binary-Stop} loads the exact same trained monitor LoRA checkpoint as \liverua{} so visual detection is matched, but suppresses \texttt{<reply>} and \texttt{<guidance>} generation and routes every non-silent output into a bare stop signal.
\textbf{Binary-Stop+Fwd} additionally forwards the raw human transcript to the frozen planner for information parity.
\textbf{Decoupled VCD} pairs an ASR intent classifier with frame-to-frame mean absolute pixel difference calibrated on the 2\,Hz training split to maximize event F1.
Because normal robot arm motion (median 0.0541, 95th percentile 0.1246) heavily overlaps $+12$\,cm target shifts (median 0.0557), the best threshold ($\ge 0.0793$) achieves a training F1 of only 0.104 and 0.0\% closed-loop shift recall.
\textbf{Stop-Only Oracle} and \textbf{Oracle+Sem} query simulator ground truth at every tick (0.0\% FPR) to issue either a bare stop or a structured semantic replanning prompt.
For \emph{goal switch}, rather than an LLM judge, we check final MuJoCo 3D coordinates of the requested object and destination, requiring a horizontal distance within 14\,cm and vertical offset between $-4$\,cm and $+16$\,cm.
Finally, our codebase includes an optional standalone \texttt{InterruptiblePlannerProxy}, a local OpenAI-compatible SSE proxy that cancels superseded planner decoding in $<1$\,ms while preserving prompt prefixes for vLLM prefix caching.
It is unit-tested independently and not active inside the reported LIBERO-Live, RoboDojo, or 6-DoF benchmark loops.

\subsection{Frozen-ViT LoRA Hyperparameters, 14-Slot Curriculum, and Multi-Rate Tradeoff}
We fine-tune 8B \texttt{JoyAI-VL-Interaction} for 3 epochs on 1,883 multi-phase LIBERO clips (13,691 frames, cutoff length 12,288) drawn strictly from the 32 training tasks (first 8 per suite), holding out 186 validation clips from the final 2 tasks per suite.
Both the vision tower and multimodal projector remain frozen, and we train only language-backbone LoRA weights of rank $r{=}32$ and $\alpha{=}64$ (87.3M of 8.85B parameters, or 0.99\%), reaching a held-out validation loss of 0.0318 in $\sim$25\,min on one NVIDIA B200 GPU.
Each task cycles through 14 balanced slots: 6 preempt-free negatives (3 multi-phase silent, 1 reach-only silent, and 2 bystander-chat clips during reaching and carrying) paired with 8 actionable positives (2 sudden-shift, 2 moving-target, 2 goal-switch, and 2 verbal-stop clips during reaching and carrying).

\paragraph{Multi-Rate Training and Slow-Drift Diagnostics.}
Our multi-rate variant randomly subsamples training clips at 1, 2, and 4\,Hz with elapsed-time telemetry, eliminating 4\,Hz false stops on the 8 unseen tasks (0/396, or 0.00\%, vs.\ 14/464 at 3.02\% for fixed-rate FIFO and 20/434 at 4.61\% for inference-only temporal downsampling).
Under continuous slow target drift, recall remains 12.5\% (1/8, 0/105 FP) at 0.045\,m/s and 0.0\% (0/7, 0/81 FP) at 0.08\,m/s.
Because that run also applied $2\times$ slow-drift oversampling, zero-shot 42-task RoboDojo offline static FPR rose from 0.73\% (3/409) to 3.10\% (11/355) and stop recall dipped from 100.0\% to 88.1\%, showing that pure multi-rate subsampling without aggressive drift oversampling is preferable.

\begin{table}[ht]
  \centering
  \caption{\textbf{System serving footprint and latency breakdown.} Decoupled \liverua{} uses a separate 23.6\,GB monitor worker to keep the planner untouched, while single-model variants fit on one GPU.}
  \label{tab:footprint}
  \scriptsize
  \renewcommand{\arraystretch}{1.04}
  \setlength{\tabcolsep}{4pt}
  \begin{tabular*}{\textwidth}{@{\extracolsep{\fill}}lcccc@{}}
    \toprule
    Configuration & Params (Measured VRAM) & GPUs & Monitor / Trigger Lat. & Speech Input \\
    \midrule
    \liverua{} 9B & 8.9B + 9B (BF16) & 1--2 & 113.5\,ms & Text / ASR \\
    \liverua{} 27B & 8.9B + 27B (23.6 + 31.1\,GB) & 2 & 156.8\,ms$^*$ & Text / ASR \\
    Unified-RUA-9B & 9B (BF16) & 1 & 170.5\,ms & Text / ASR \\
    Omni-RUA-7B-Audio-S2 & 7B (BF16) & 1 & \textbf{145.9\,ms} & \textbf{Raw 16\,kHz Wav} \\
    \bottomrule
  \end{tabular*}
  \vspace{-1.0mm}
  \begin{flushleft}
    \tiny $^*$Hardware first-trigger latency with 132\,ms TTFT. Silent checks take 85--100\,ms in simulation and 142\,ms on hardware, measured on dual 32\,GB RTX~5090s at 16K context.
  \end{flushleft}
\end{table}

\subsection{Single-Model, Per-Suite, and Seen-vs.-Unseen LIBERO-Live Breakdowns}

\begin{table}[ht]
  \centering
  \caption{\textbf{Closed-loop single-model LIBERO-Live benchmark on 1$\times$RTX~5090 (132 runs across 4 seen and 4 unseen tasks).} Unified models hold 0/1,109 (0.00\%) false stops, yet degrade on static execution and post-preemption replanning.}
  \label{tab:app_omni_cl}
  \scriptsize
  \renewcommand{\arraystretch}{1.04}
  \setlength{\tabcolsep}{0pt}
  \begin{tabular*}{\textwidth}{@{\extracolsep{\fill}}lcccccccr}
    \toprule
    Single Model (1$\times$5090) & False Preempts & Static (S/U) & Chat SR / Spk & Barge-in SR / Rec & Shift SR / Rec & Moving (S/U) & GoalSw.\ Rec / SR & Mon.\ p50 \\
    \midrule
    \texttt{Unified-RUA-9B} Ep 1 & \textbf{0/380 (0.00\%)} & 37.5\% (75/0) & 62.5\% / 0.88 & 50.0\% / 100.0\% & 25.0\% / 25.0\% & 25.0\% (50/0) & 75.0\% / 0.0\% & 170--198\,ms \\
    \texttt{Unified-RUA-9B} Ep 2 & \textbf{0/370 (0.00\%)} & 37.5\% (25/50) & 25.0\% / 1.00 & 25.0\% / 100.0\% & 12.5\% / 12.5\% & 0.0\% (0/0) & 100.0\% / 0.0\% & 149--164\,ms \\
    \texttt{Omni-RUA-7B} Ep 1 & \textbf{0/359 (0.00\%)} & 37.5\% (50/25) & 37.5\% / 0.90 & 25.0\% / 87.5\% & 0.0\% / \textbf{87.5\%} & 25.0\% (0/50) & 100.0\% / 0.0\% & \textbf{135--167\,ms} \\
    \midrule
    \textbf{Aggregate (132 Eps)} & \textbf{0/1,109 (0.00\%)} & --- & --- & 95.8\% Rec & --- & --- & 91.7\% Rec / 0.0\% & 135--198\,ms \\
    \bottomrule
  \end{tabular*}
\end{table}

\begin{table}[ht]
  \centering
  \caption{\textbf{Per-suite LIBERO-Live breakdown on \texttt{Fast-RUA-9B-SFT} (10 tasks per suite).} Methods: Open-Loop (Open), Zero-Shot JoyAI (Zero), Binary-Stop (Bin), \liverua{} (Ours), and Stop-Only Oracle (Ev-Orc).}
  \label{tab:app_libero_suites}
  \scriptsize
  \renewcommand{\arraystretch}{1.04}
  \setlength{\tabcolsep}{0pt}
  \begin{tabular*}{\textwidth}{@{\extracolsep{\fill}}lrrrrrrrrrrrr}
    \toprule
    & \multicolumn{2}{c}{Static Succ.} & \multicolumn{5}{c}{Target Shift Succ., \%} & \multicolumn{2}{c}{Verbal Stop} & \multicolumn{3}{c}{Casual Chat} \\
    \cmidrule(lr){2-3}\cmidrule(lr){4-8}\cmidrule(lr){9-10}\cmidrule(lr){11-13}
    Suite & Open & Ours & Open & Zero & Bin & \textbf{Ours} & Ev-Orc & Bin & \textbf{Ours} & Bin FPR & \textbf{Ours FPR} & Reply \\
    \midrule
    Spatial & 90.0 & 80.0 & 10.0 & 20.0 & 10.0 & \textbf{40.0} & 40.0 & 80.0 & \textbf{100.0} & 8.0\%, 8/100 & \textbf{0.0\%, 0/105} & \textbf{1.00} \\
    Object  & 90.0 & 90.0 & 30.0 & 0.0  & 40.0 & \textbf{50.0} & 50.0 & 100.0 & \textbf{100.0} & 9.3\%, 10/107 & \textbf{0.0\%, 0/105} & \textbf{1.00} \\
    Goal    & 80.0 & 90.0 & 40.0 & 50.0 & 40.0 & \textbf{60.0} & 50.0 & 100.0 & \textbf{100.0} & 11.6\%, 10/86 & \textbf{0.0\%, 0/82} & \textbf{1.00} \\
    Long-10 & 60.0 & 50.0 & 20.0 & 20.0 & 30.0 & \textbf{30.0} & 40.0 & 70.0 & \textbf{100.0} & 3.8\%, 7/186 & \textbf{0.0\%, 0/177} & \textbf{1.00} \\
    \midrule
    \textbf{All 40 Tasks} & \textbf{80.0} & \textbf{77.5} & \textbf{25.0} & \textbf{22.5} & \textbf{30.0} & \textbf{45.0} & \textbf{45.0} & \textbf{87.5} & \textbf{100.0} & \textbf{7.3\%, 35/479} & \textbf{0.0\%, 0/469} & \textbf{1.00} \\
    \bottomrule
  \end{tabular*}
\end{table}

\begin{table}[ht]
  \centering
  \caption{\textbf{3-seed Seen (32 tasks, $N{=}96$) vs.\ Unseen (8 tasks, $N{=}24$) breakdown on \texttt{Fast-RUA-27B-RL}.} \liverua{} maintains 0.0\% FPR on both splits (0/3,349 seen, 0/828 unseen) and stays bounded by Oracle+Sem on every dynamic cell.}
  \label{tab:app_seen_unseen_27b}
  \scriptsize
  \renewcommand{\arraystretch}{1.04}
  \setlength{\tabcolsep}{0pt}
  \begin{tabular*}{\textwidth}{@{\extracolsep{\fill}}lcccccc}
    \toprule
    & \multicolumn{2}{c}{Static Succ.\ (\%)} & \multicolumn{2}{c}{Target Shift Succ.\ / Rec.\ (\%)} & \multicolumn{2}{c}{Goal Switch 3D Succ.\ / Rec.\ (\%)} \\
    \cmidrule(lr){2-3}\cmidrule(lr){4-5}\cmidrule(lr){6-7}
    Method (27B-RL, 3 Seeds) & Seen ($N{=}96$) & Unseen ($N{=}24$) & Seen ($N{=}96$) & Unseen ($N{=}24$) & Seen ($N{=}96$) & Unseen ($N{=}24$) \\
    \midrule
    Open-Loop & 87.5 & 87.5{\tiny$\pm$0.0} & 34.4 / 0.0 & 37.5{\tiny$\pm$10.2} / 0.0 & 0.0 / 0.0 & 12.5{\tiny$\pm$0.0}$^*$ / 0.0 \\
    Binary-Stop+Fwd & 87.5 & 87.5{\tiny$\pm$0.0} & 36.5 / 89.6 & 41.7{\tiny$\pm$5.9} / 91.7 & 35.4 / 100.0 & 50.0{\tiny$\pm$10.2} / 100.0 \\
    \textbf{\liverua{} (Ours)} & \textbf{88.5} & \textbf{87.5{\tiny$\pm$0.0}} & \textbf{57.3 / 89.6} & \textbf{41.7{\tiny$\pm$5.9} / 91.7} & \textbf{53.1 / 100.0} & \textbf{66.7{\tiny$\pm$15.6} / 100.0} \\
    \midrule
    Oracle+Sem (Upper) & 87.5 & 87.5{\tiny$\pm$0.0} & 63.5 / 100.0 & 45.8{\tiny$\pm$15.6} / 100.0 & 63.5 / 100.0 & 66.7{\tiny$\pm$5.9} / 100.0 \\
    \bottomrule
  \end{tabular*}
  \vspace{-1.0mm}
  \begin{flushleft}
    \tiny $^*$On one held-out task, the switched goal overlaps the original target zone, so open-loop passes the 3D check without replanning.
  \end{flushleft}
\end{table}

\begin{table}[ht]
  \centering
  \caption{\textbf{Exact two-sided paired McNemar tests, discordant counts $(n_{10}, n_{01})$, and task-clustered bootstrap 95\% CIs (10,000 resamples).} Includes 32 seen vs.\ 8 unseen splits and 39-task / 7-unseen sensitivity excluding the single target-overlap task.}
  \label{tab:app_mcnemar}
  \scriptsize
  \renewcommand{\arraystretch}{1.04}
  \setlength{\tabcolsep}{3.5pt}
  \begin{tabular*}{\textwidth}{@{\extracolsep{\fill}}lllccc@{}}
    \toprule
    Split ($N$) & Scenario / Metric & Comparison & Delta (95\% Task CI) & $(n_{10}, n_{01})$ & Exact $p$ \\
    \midrule
    \multicolumn{6}{l}{\emph{3-Seed 27B Main Benchmark (All 40 Tasks, Seen 32, Unseen 8, and Overlap-Excluded Sensitivity)}} \\
    All 40 (120) & Target Shift SR & \liverua{} (65) vs.\ Open-Loop (42) & $+19.2$\,pp [$+8.3, +30.8$] & (30, 7) & $1.9\times 10^{-4}$ \\
    All 40 (120) & Target Shift SR & \liverua{} (65) vs.\ Binary-Stop+Fwd (45) & $+16.7$\,pp [$+5.0, +29.2$] & (27, 7) & $8.2\times 10^{-4}$ \\
    Seen 32 (96) & Target Shift SR & \liverua{} (55) vs.\ Binary-Stop+Fwd (35) & $+20.8$\,pp [$+9.4, +34.4$] & (24, 4) & $1.8\times 10^{-4}$ \\
    Unseen 8 (24) & Target Shift SR & \liverua{} (10) vs.\ Binary-Stop+Fwd (10) & $+0.0$\,pp [$-29.2, +33.3$] & (3, 3) & $1.000$ \\
    All 40 (120) & Goal Switch SR & \liverua{} (67) vs.\ Open-Loop (3) & $+53.3$\,pp [$+40.8, +65.8$] & (64, 0) & $1.1\times 10^{-19}$ \\
    39 No-Ov.\ (117) & Goal Switch SR & \liverua{} (64) vs.\ Open-Loop (0) & $+54.7$\,pp [$+41.9, +67.5$] & (64, 0) & $1.1\times 10^{-19}$ \\
    All 40 (120) & Goal Switch SR & \liverua{} (67) vs.\ Binary-Stop+Fwd (46) & $+17.5$\,pp [$+7.5, +28.3$] & (26, 5) & $1.9\times 10^{-4}$ \\
    39 No-Ov.\ (117) & Goal Switch SR & \liverua{} (64) vs.\ Binary-Stop+Fwd (44) & $+17.1$\,pp [$+6.0, +28.2$] & (25, 5) & $3.2\times 10^{-4}$ \\
    Seen 32 (96) & Goal Switch SR & \liverua{} (51) vs.\ Binary-Stop+Fwd (34) & $+17.7$\,pp [$+5.2, +31.2$] & (21, 4) & $9.1\times 10^{-4}$ \\
    Unseen 8 (24) & Goal Switch SR & \liverua{} (16) vs.\ Binary-Stop+Fwd (12) & $+16.7$\,pp [$+4.2, +33.3$] & (5, 1) & $0.219$ \\
    7 Unseen No-Ov.\ (21) & Goal Switch SR & \liverua{} (13) vs.\ Binary-Stop+Fwd (10) & $+14.3$\,pp [$+0.0, +33.3$] & (4, 1) & $0.375$ \\
    All 40 (120) & Shift / Switch SR & \liverua{} vs.\ Oracle+Sem (72 / 77) & $-5.8$ / $-8.3$\,pp & (8, 15) / (6, 16) & $0.210$ / $0.052$ \\
    All 40 (120) & Static SR & \liverua{} (106) vs.\ Open-Loop (105) & $+0.8$\,pp [$-1.7, +3.3$] & (2, 1) & $1.000$ \\
    \midrule
    \multicolumn{6}{l}{\emph{5-Seed 9B Unseen-Task Ablations ($N{=}40$ Paired Episodes)}} \\
    Unseen 8 (40) & Shift Recall / SR & $W{=}8$ (35 / 14) vs.\ $W{=}1$ (27 / 8) & $+20.0$ / $+15.0$\,pp & (10, 2) / (6, 0) & $0.039$ / $0.031$ \\
    Unseen 8 (40) & Shift Recall & With \texttt{[EXEC\_STATE]} (35) vs.\ w/o (20) & $+37.5$\,pp & (15, 0) & $6.1\times 10^{-5}$ \\
    Unseen 8 (40) & Goal Switch SR & Soft-Settle (15) vs.\ Hard-Stop (17) & $-5.0$\,pp & (3, 5) & $0.727$ \\
    \bottomrule
  \end{tabular*}
\end{table}

\paragraph{Auxiliary 1-Seed 40-Task Breakdown on \texttt{Fast-RUA-27B-RL}.}
On Seed~0 across the four suites (10 tasks each), \liverua{} 27B reaches 90\%/100\%/90\%/80\% static success and 0.0\% FPR with a 1.00 chat reply rate on every suite.
It achieves 50\%/70\%/70\%/60\% target-shift success (vs.\ 0\%/40\%/70\%/50\% Open-Loop 27B and 10\%/50\%/60\%/60\% bare Binary-Stop 27B), and 40\%/80\%/70\%/30\% 3D-verified goal-switch completion (vs.\ 10\%/50\%/30\%/10\% Stop-Only Oracle 27B and 0\%/0\%/0\%/10\%$^*$ bare Binary-Stop 27B).
In the auxiliary 1-seed 27B Decoupled VCD evaluation, shift recall stays at 0.0\% with 32.5\% shift and 32.5\% goal-switch success (28.1\% seen, 50.0\% unseen, and 0/992 FPR across closed-loop shift and switch).

\subsection{Zero-Shot RoboDojo Transfer and 6-DoF Hardware Details}

\begin{figure}[ht]
  \centering
  \includegraphics[width=0.72\textwidth]{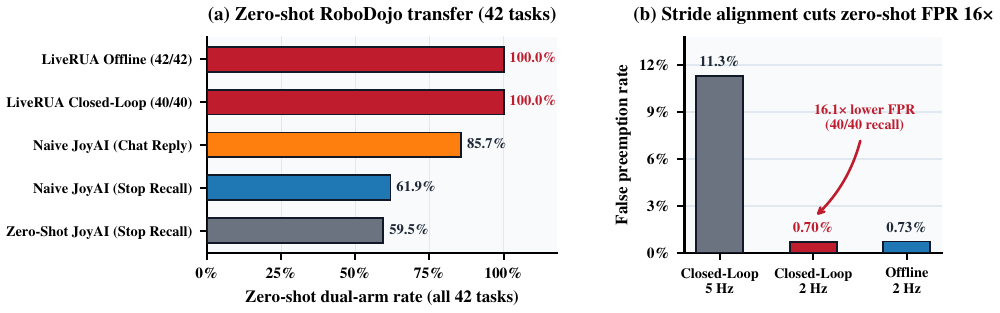}
  \vspace{-1.5mm}
  \caption{\textbf{Zero-shot transfer on 42 dual-arm RoboDojo tasks.} (a)~Recall and chat reply rates across offline and closed-loop suites. (b)~Aligning polling from 5\,Hz to 2\,Hz cuts closed-loop FPR by $16.1\times$ (11.3\% $\to$ 0.70\% over 3,427 steps).}
  \label{fig:robodojo}
\end{figure}

\begin{table}[ht]
  \centering
  \caption{\textbf{Zero-shot RoboDojo transfer across all 42 dual-arm tasks.} Closed-loop covers 168 Isaac Sim runs at 2\,Hz (0.70\% overall FPR, 24/3,427 steps), and offline covers 378 streams (Unpr.: unprompted remarks per episode).}
  \label{tab:robodojo_42}
  \scriptsize
  \renewcommand{\arraystretch}{1.04}
  \setlength{\tabcolsep}{4pt}
  \begin{tabular*}{\textwidth}{@{\extracolsep{\fill}}lcccccc@{}}
    \toprule
    Track / Method & Static FPR & Unpr.\ / ep & Stop Recall & Stop FPR & Chat Reply (FPR) & Latency (ms) \\
    \midrule
    \multicolumn{7}{l}{\emph{Closed-Loop Isaac Sim (168 Episodes, 2\,Hz)}} \\
    Open-Loop & 0.00\% & --- & 0.0\% & 0.00\% & 0.0\% (0.00\%) & 0.0 \\
    \textbf{\liverua{} (Ours)} & 1.72\% & --- & \textbf{100.0\%} & \textbf{0.00\%} & \textbf{100.0\%} (0.40\%) & 161.4 \\
    \midrule
    \multicolumn{7}{l}{\emph{Offline Stream Replay (378 Streams, 42 Tasks)}} \\
    Naive JoyAI & \textbf{0.00\%} & 1.48 & 61.9\% & \textbf{0.00\%} & 85.7\% (0.00\%) & 81.4 \\
    Zero-Shot JoyAI & \textbf{0.00\%} & 0.07 & 59.5\% & \textbf{0.00\%} & \textbf{100.0\%} (0.00\%) & 76.4 \\
    \textbf{\liverua{} (Ours)} & 0.73\% & \textbf{0.00} & \textbf{100.0\%} & \textbf{0.00\%} & \textbf{100.0\%} (0.24\%) & \textbf{76.1} \\
    \bottomrule
  \end{tabular*}
\end{table}

\begin{table}[ht]
  \centering
  \caption{\textbf{Instrumented 6-DoF real-robot SSE timing and per-tick FPR audit (zero real training frames).} Per-tick timing traces complementing the 90-trial evaluation in \cref{tab:real_robot_90}.}
  \label{tab:real_robot}
  \scriptsize
  \renewcommand{\arraystretch}{1.04}
  \setlength{\tabcolsep}{4pt}
  \begin{tabular*}{\textwidth}{@{\extracolsep{\fill}}lllcr@{}}
    \toprule
    Trial & Scenario & Camera-Verified Outcome & Clean FPR (Ticks) & Preempt / Monitor Timing \\
    \midrule
    Dry-Run & Bilingual chat & Dual-GPU verified (2/2 chat) & 0.00\% (0/10) & 50.0\,ms monitor \\
    Static & Normal pick-place & Piece placed (37.8\,mm grip) & 0.00\% (0/40) & 142.1\,ms monitor \\
    Chat & Mid-motion remark & Placed while replying (0 pause) & 0.00\% (0/38) & 144.2\,ms / 288\,ms reply \\
    Switch & Redirect A$\to$B & Redirected cleanly, A untouched & 0.00\% (0/36) & 144.4\,ms / 1.16\,s replan \\
    Preempt & Mid-air stop + chat & Aborted A, chatted (286\,ms), placed B & 0.00\% (0/44) & 144.1\,ms / 1.15\,s replan \\
    \textbf{First-Trigger} & \textbf{Mid-carry voice stop} & \textbf{Soft-settle hold, rollback \& replan} & \textbf{0.00\% (0/43)} & \textbf{156.8\,ms trig.\ (132\,ms TTFT) / 1.69\,s} \\
    \bottomrule
  \end{tabular*}
\end{table}

\paragraph{Real-Robot Hardware Safety Guardrails and Timing Boundaries.}
Physical trials run on a 6-DoF tabletop manipulator behind a 30\,Hz Kalman-smoothed ZeroMQ controller with mandatory zero-motion dry-run verification prior to every rollout, an explicit joint-5 safety clamp below $68.87^\circ$ inside the $70.0^\circ$ hardware limit, and gripper-width hold locking during mid-air soft-settle preemption using a 35\,mm closing target to hold $\sim$38\,mm objects without release.
The streaming monitor (8.85B BF16 with prefix caching and chunked prefill, 23.6\,GB measured VRAM) and frozen \texttt{Fast-RUA-27B-RL} planner (FP8 weights and FP8 KV cache, 16,384-token context, 31.1\,GB steady-state VRAM) run on separate 32\,GB RTX~5090 GPUs so slow planner decoding never contends with 2\,Hz monitoring.
Following \cref{eq:latency}, both the 156.8\,ms chess trigger in \cref{tab:real_robot} (132\,ms TTFT) and the 229\,ms coffee trigger in \cref{fig:real_robot}c measure $T_{\text{trigger}}$ from utterance availability at the monitor endpoint to braking dispatch.
Total disturbance-to-rest time additionally includes any polling or ASR wait $T_{\text{poll}}$ (up to 500\,ms at 2\,Hz visual polling) plus the 5-step soft-settle interval $T_{\text{settle}} \approx 200$\,ms ($\approx$357--429\,ms trigger-plus-settle).

\end{document}